\documentclass[letterpaper, 10 pt, conference]{ieeeconf}  

\IEEEoverridecommandlockouts                              

\usepackage{amsmath}  
\usepackage{amssymb}  
\usepackage{graphicx} 
\usepackage{booktabs} 
\graphicspath{{figures/}} 
\usepackage{cite} 
\usepackage{graphicx}
\usepackage[caption=false,font=footnotesize]{subfig}
\usepackage{url}

\usepackage{graphicx}
\usepackage{wrapfig}

\makeatletter
\@ifundefined{IEEEbiography}{%
  
}{}
\makeatother

\title{\LARGE \bf
Learning Rider Habits for Automatic Gear Shift Prediction on Smart Bicycles with Environment Sensing
}

\author{Huei-Yung Lin$^{1,2}$, Cheng-Hsueh Ho$^{2}$, Chuan-Chi Chang$^{1}$, and Chin-Chen Chang$^{3}$%
\thanks{The support of this work in part by the Ministry of Science and Technology of Taiwan under Grant NSTC 113-2221-E-027-092 is gratefully acknowledged.}%
\thanks{$^{1}$Huei-Yung Lin and Chuan-Chi Chang are with the Department of Computer Science and Information Engineering, National Taipei University of Technology, Taipei 106, Taiwan.}%
\thanks{$^{2}$Huei-Yung Lin and Cheng-Hsueh Ho are with the Department of Electrical Engineering, National Chung Cheng University, Chiayi 621, Taiwan.}%
\thanks{$^{3}$Chin-Chen Chang is with the Department of Computer Science and Information Engineering, National United University, Miaoli 360302, Taiwan; ccchang@nuu.edu.tw.}%
}

\begin{document}

\nocite{*} 
\maketitle
\thispagestyle{empty}
\pagestyle{empty}

\begin{abstract}

With the advancement of recent transportation technologies, our lives have become increasingly convenient. However, environmental pollution has also continued to grow more severely.Riding bicycles for commute or travel is not only environmentally friendly but beneficial to the physical health.
During cycling, gear shifting is an important factor that affects both riding experience and moving speed.In this paper, we  integrate the environmental information and physiological data of the cyclist to predict proper gear shifting of the ride.Unlike previous studies on the automatic vehicle transmission, bicycle's gear changes need to consider the human rider as the primary power source, which introduces more complexities to the problem.In this work, real-world cycling data are collected using a smart bicycle platform for model training.Machine learning techniques are applied to predict and analyze the gear shifting behavior.A two-stage training framework which incorporates the previous gear status is used to address the issue of frequent gear changes.Consequently, riding discomfort caused by incorrect gear shifting can be mitigated significantly.Experimental results demonstrate that the proposed technique can accurately predict bicycle gears, and is feasible for real-world applications.Code and datasets are available at 
\url{https://github.com/Ella-neko/Smart-Bicycle.git}.

\end{abstract}


\section{INTRODUCTION}

In past decades, technological advancements have brought convenience to our daily life.However, environmental pollution has also become increasingly severe, particularly due to transportation made by automotive industry. Although electric vehicles continue to develop, electricity generation still interfers the nature.The use of bicycles for transportation is not only environment friendly but also able to promote our physical health.Nevertheless, riding with an inappropriate gear might reduce cycling efficiency and cause strain or injury. 
For better user experiences, it is desired to focus more on steering, padaling and braking, rather than being distracted by manual gear control \cite{liu2022research,wang2022automatic}.

This study aims to investigate an intelligent bicycle platform with automatic gear-shifting capability, enabling riders to pay more attention on environmental perception.The gear-shifting decisions are determined by an intelligent mechanism based on the interaction between the riding environment and the cyclist.Although the concept is similar to the automatic transmission systems in vehicles, a major difference is that, human physical power as the primary power source, must be incorporated into the learning process and model training \cite{lee2025fuzzy,lin2021development}.In addition to the factors from environments, the system will also be influenced by the time-varying physiological state of the rider.

In recent years, decision-making approaches based on machine learning and deep learning have been widely developed.However, in the bicycle related research, the available datasets only contain origin-destination information and corresponding timestamps, which provide limited support for gear prediction tasks \cite{ferster2023developing,lukawska2023joint}.In practical application scenarios, automatic gear shifting still faces several challenges.The riding environments are highly dynamic, where various factors such as road slope and surface conditions significantly influence the gear selection.Moreover, individual differences among riders, including physiological conditions and pedaling habits, might vary over time and further complicate the prediction.The frequent gear switching within a short period will degrade the riding stability and overall user experience.Therefore, designing a stable and accurate automatic gear-shifting strategy which simultaneously accounts for environmental variabilities and individual differences remains a critical challenge\cite{oberle2026inclination,ou2026systematic}.

In this work, an intelligent bicycle system is designed to collect real-time environmental and physiological information through multiple sensors.Machine learning techniques are employed to determine the optimal riding gear in real time.In addition, a two-stage model training strategy by incorporating previous gear information is proposed to mitigate the issue of high-frequency gear shifting.It enables the cyclists to focus on riding-related tasks without being distracted by gear selection, while maintaining a stable and comfortable ride.The proposed system is applicable not only to daily commute scenarios, but also to sports training and intelligent transportation system. 

The main contributions of this paper are as follows:
\begin{itemize}
\item A smart bicycle system capable of real-time acquisition of environmental data, rider's physiological signals, and cycling speed is developed.
\item Machine learning-based automatic gear-shifting models are proposed to improve riding efficiency and comfort.
\item A two-stage training strategy is introduced to reduce the high-frequency gear switching.
\end{itemize}


\section{Related Work}

Recent studies on the sustainable urban mobility have shown that bicycles play an important role in transportation in many large cities \cite{cunha2023equity,fenu2021bicycle}.However, riding bicycles with unsuitable gears not only prolongs transportation time but might also result in physical unnecessary exertion and increase the risk of sports injuries \cite{atencio2021arduino}.To cope with this problem, many researchers have investigated various machine learning-based methods for gear shifting.Although the available techniques are mainly applied to automobiles and motorcycles, the core concept of determining gear selection through real-time environmental information and rider interaction has the potential to be extended to bicycle systems \cite{savaresi2022optimal}.

Over the years, research on automatic gear-shifting systems has evolved from relying on single-source vehicle state information toward multi-source information fusion-based decision frameworks \cite{park2024variable,wang2022automatic}.Early approaches mainly utilized the vehicle dynamic parameters, including speed and cadence, as the basis for gear-shifting decisions \cite{xiangwei2026comprehensive}.The subsequent studies have further incorporated road slope, environmental condition, and the load information to enhance the system adaptability under complex riding scenarios \cite{wang2024fuzzy}.With the advances of intelligent sensing technologies, recent works have integrated rider physiological data to further improve the adaptability and personalization of gear-shifting strategies.

\subsection{Speed and Vehicle Status as Predictors}

The use of speed and vehicle state for gear prediction mainly focuses on the powertrain control, rather than adapting to the impact of environmental changes \cite{tamada2020review,sun2005challenges}.Ye {\it et al.} employed a deep recurrent neural network for gear shifting decision \cite{ye2020drnn}.An 8-speed gearbox for a specific vehicle model was selected experimentally, and the relative fuel volume and vehicle speed were used as inputs to the neural network.Subsequently, a shift logic model was constructed using MATLAB/Stateflow, which was then utilized to generate data for network model training and evaluation.Experimental results demonstrated that DRNN has achieved better adaptability and accuracy under different speeds as well as acceleration and deceleration conditions.

Tandon {\it et al.} measured pedaling frequency and wheel speed using two sensors and converted the signals into voltage inputs for the electronic control unit (ECU) \cite{tandon2010design}.The ECU compares the sensor signals with a pre-defined pedaling frequency range, and automatically adjusts the gear to maintain a comfortable and efficient cadence.Furthermore, the system can be extended to allow cyclists to customize the cadence range according to their personal riding habits.A shifting system was designed to calculate the critical shift speed by sensing moving speed, crank speed, and motor's power consumption \cite{zambrano2023design}.Based on the control logic, the system automatically performs upshifting and downshifting, while a stepper motor combined with a steel wire mechanism actuates the existing transmission to achieve precise and rapid gear changes.

Pagliari {\it et al.} \cite{pagliari2023innovative} proposed a three-speed automatic internal gear hub based on a planetary gear mechanism.It enhanced the flexibility of gear ratio selections in the transmission system.The system automatically switches gears according to vehicle speed, enabling riders to maintain a relatively low and stable cadence and pedaling torque under varying riding conditions.This design can reduce frequent gear shifting and improve the  overall riding comfort.Their simulation results demonstrated that, compared with conventional two-speed automatic internal gear hubs, the proposed three-speed design effectively reduces the required pedaling torque and provides more uniform power outputs, which makes it suitable for urban commuting scenarios.

\subsection{Speed Combined With Environmental Information and Physical Load as Predictors}

To address the effect of the external environmental factors in addition to internal power conversion, Lei {\it et al.} proposed an adaptive shifting strategy for automatic transmission vehicles based on generalized payload recognition \cite{lei2015adaptive}.By integrating existing vehicle sensor data, such as engine torque and moving speed, the difference between the driving torque and the drag torque under zero-load conditions is defined as a generalized load.The parameter reflects various driving conditions, including road slope, payload, and aerodynamic resistance.The shift curves under flat-road and maximum slope conditions are then used to normalize the generalized load and perform the linear interpolation, and enables shift timing adjustments according to real-time load conditions.Similarly, Meng and Jin analyzed the gear shifting problem on slopes from the vehicle dynamics \cite{meng2018slope}.They proposed a composite shift strategy which includes dynamic shifting for uphill driving, safety-oriented shifting for downhill driving, and economical shifting for gentle slopes.Its effectiveness was validated via driver-in-the-loop simulations using the MATLAB/Simulink dynamic simulation platform.

Zhang and Yin  proposed an adaptive control method for load and road slope in electric power-assisted bicycles (EPAC).The approach was based on a disturbance observer architecture and estimated road slope and payload by processing bicycle speed and pedaling force signals \cite{kai2017control}.The system then adjusted the motor assistance ratio in real time according to the estimation.This allowed the assistance power output to dynamically adapt to changes in riding environment and load conditions.Lately, Lee and You \cite{lee2025fuzzy} proposed a fuzzy logic controller (FLC) that integrated acceleration and road slope information, replacing conventional approaches that relied solely on speed or cadence as control inputs.By applying fuzzy inference rules to determine the riding state, the system reduced frequent gear shifting and maintained cadence within a predefined range.
In addition, the proposed FLC allowed the riders to customize the target cadence according to individual pedaling characteristics to enhance system adaptability and flexibility.The experiments demonstrated that the method effectively reduced acceleration fluctuations and stabilized gear-shifting behavior, with a 20\% improvement in safety performance.

Nevertheless, most existing works determine the gear shifting primarily based on moving speed, crank speed, and environmental information.Bicycles rely on human power as main driving source.Thus, in addition to the above parameters, the rider's physiological and physical state need to be considered in predictive gear shifting design.Under different riding conditions, human physical capabilities become an uncertain yet essential parameter in the model.To address this problem, Lin and Wu \cite{lin2021development} proposed a gear shifting approach that incorporates both rider's physiological data and environmental information.However, the capability of gear change prediction based on the physiological state remains limited.No sophisticated learning-based approaches are adopted for prediction.


\section{Hardware System and Data Acquisition}

\begin{figure}[tb]
  \centering
  \includegraphics[width=\columnwidth]{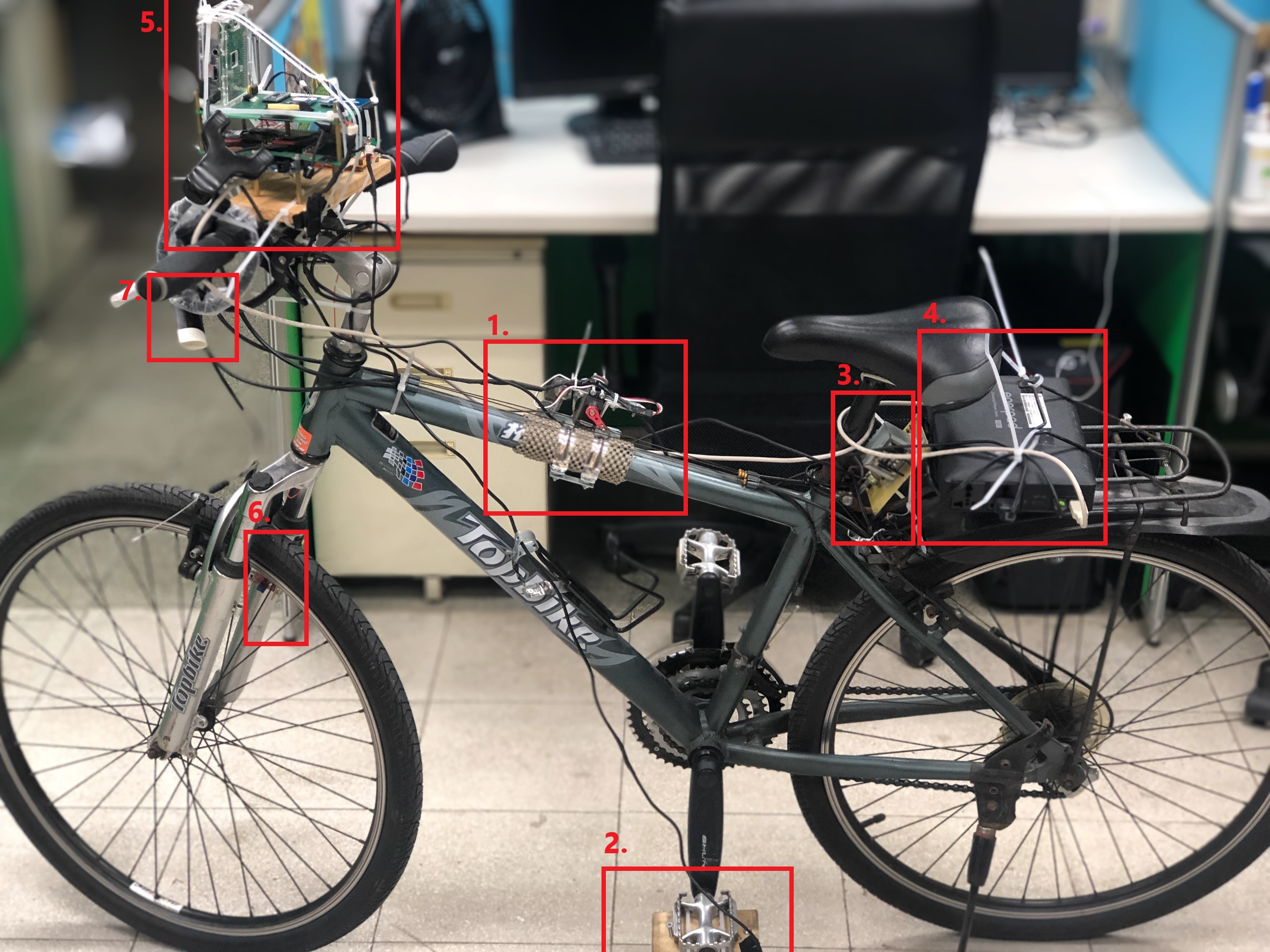}
  \caption{The prototype of enhanced IntelliBike platform used in the experiments to collect riding data and environmental information. It consists of 1. gear shifting module, 2. pressure sensor, 3. AC/DC power conversion module, 4. AC power supply, 5. Onboard computing module, 6. Hall-effect sensor, 7. finger pulse sensor.}
  \label{fig:bike}
\end{figure}

In this paper, the gear shift prediction algorithm is developed based on an improved version of the IntelliBike platform \cite{WuIntelliBike}, as illustrated in Fig.~\ref{fig:bike}.The system is able to collect the rider's physiological data and environment information during the ride, and further combined with a map to construct training and testing datasets. It consists of seven modules mounted on a bicycle, as indicated by the red bounding boxes in the figure.

\begin{itemize}
\item A motor-driven electronic gear shifting mechanism.
\item A pressure sensor for measuring pedaling force.
\item An AC/DC power conversion circuit for the servo motor.
\item The AC power supply for the hardware system.
\item Onboard computing units, including Arduino, Raspberry Pi, RTC, GPS, IMU modules, and the gear shift control unit.
\item A Hall-effect sensor used to detect riding speed.
\item A finger pulse sensor for acquiring physiological signals.
\end{itemize}

\begin{figure}[tb]
  \centering
  \includegraphics[width=\columnwidth]{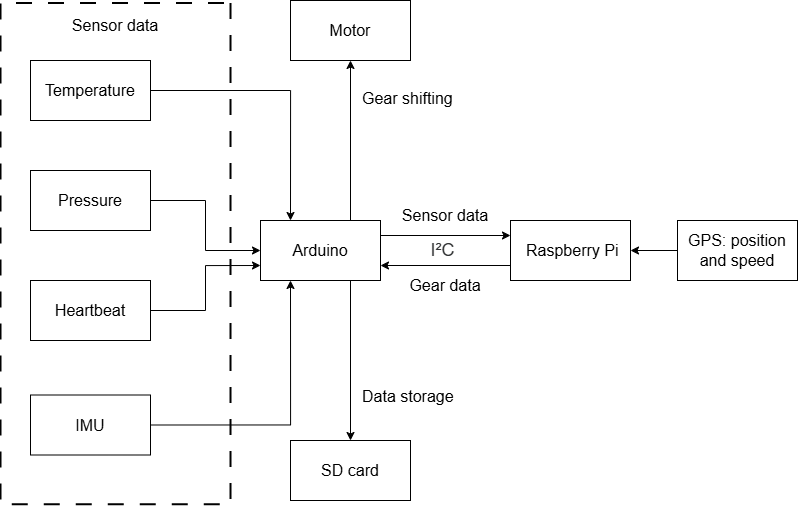}
  \caption{The onboard computing architecture which consist of a pedal pressure sensing module, gyroscope, a temperature sensor, a heart rate sensing module, a GPS module, an SD card module, and an I$^2$C multiplexer module TCA9548A for communication support, as well as a gear-shifting servo motor. The power supply provides 5V to the two development boards and additionally supplies 6.6V for driving the motor.}
  \label{hardware architecture diagram}
\end{figure}

In the onboard computing architecture, as shown in Fig.~\ref{hardware architecture diagram}, the Arduino is responsible for collecting most sensor data and controlling the motor for gear shifting.
Collected data include pedaling force, temperature, heart rate, IMU signals, and riding speed.
The pedaling force is measured by the sensor mounted on the pedal (Module 2 in Fig.~\ref{fig:bike}).Considering the high cost of pedal force sensor, a less expensive solution is adopted by fixing the pressure sensor on the pedal using a wooden support and straps.Heart rate is measured using a finger pulse sensor (Module 7 in Fig.~\ref{fig:bike}), with additional shielding to mitigate the interference from ambient light.

\begin{figure*}[t]
  \centering
  \includegraphics[width=\textwidth]{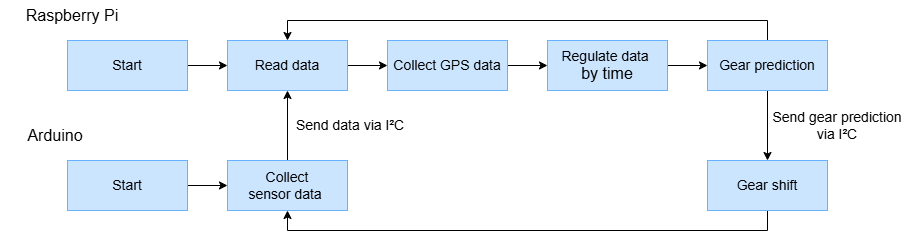}
  \caption{The onboard processing workflow. It consists of two platforms, Arduino and Raspberry Pi, for data collection and gear shifting prediction computation, respectively.}
  \label{onboard processing workflow}
\end{figure*}

The sensor data collected by Arduino are transmitted to the Raspberry Pi via the I$^2$C communication protocol, and then integrated with GPS data (including both position and speed) collected by Raspberry Pi. Compared to Arduino, Raspberry Pi provides more stable GPS connectivity and supports wireless access through SSH.Leveraging its superior computing capability, Raspberry Pi performs the gear prediction based on the sensor data, and transmits control signals back to Arduino via I$^2$C to execute gear shifting.In addition, Raspberry Pi handles data processing and uploads to a cloud database upon request.For outdoor applications, the ambient temperature may affect the rider endurance.
An NTC thermistor sensor is utilized to measure the environmental temperature.The onboard processing workflow is illustrated in Fig.~\ref{onboard processing workflow}.

\begin{figure*}[t]
  \centering
  \includegraphics[width=\textwidth]{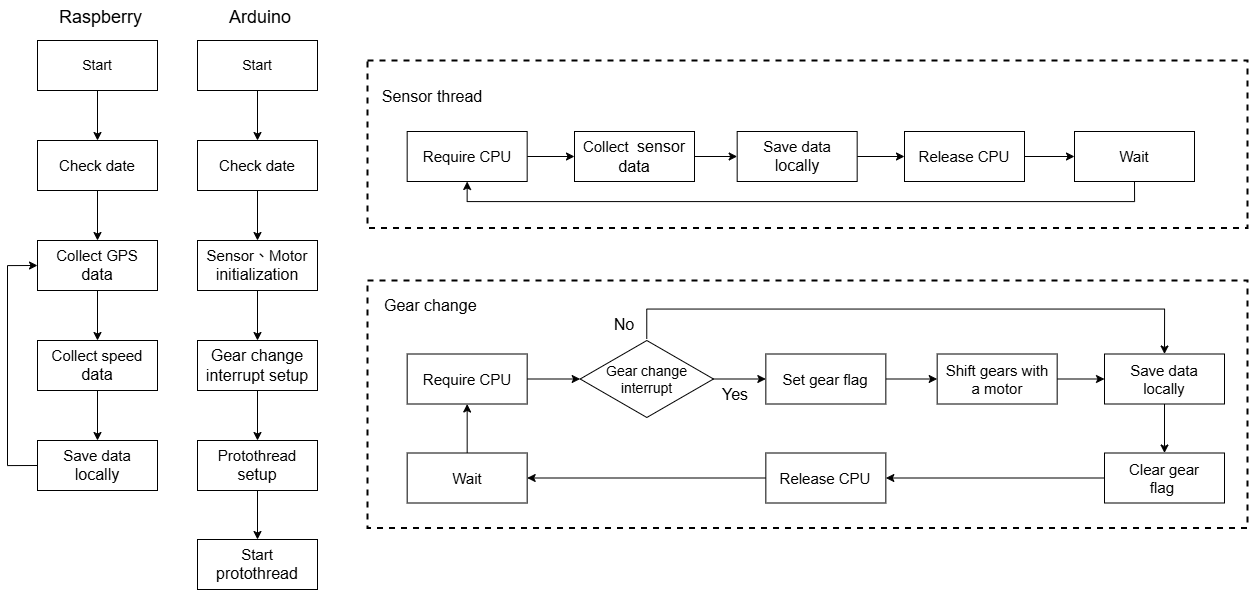}
  \caption{The system flowchart for acquiring training data. In the dataset collection process, it is not required to perform gear shift prediction. Thus, Raspberry Pi and Arduino operate independently at this stage.}
  \label{training data}
\end{figure*}

For training data collection, the sensor-based inference for gear prediction is not required.As the flowchart shown in Fig.~\ref{training data}, the data transmission between Arduino and Raspberry Pi is disabled.Similarly, repeated network connectivity verification is eliminated.The gear shifting is manually controlled  and the states are recorded as ground truth for supervised learning.We utilize protothreads to schedule the sampling process of each sensor, enabling more efficient control of sampling frequency.By improving scheduling efficiency, the frequency of interrupt events generated by the IMU is effectively reduced.Thus, the system stability is enhanced during data acquisition.

At the beginning of the training phase, Arduino initializes all sensors and motor modules, and then configures the interrupt service routine for gear shifting.When interrupts are triggered, the system determines gear upshifting or downshifting based on button input, and records the corresponding gear transitions as labeled data according to user operations.During the testing phase, the system performs real-time gear prediction based on sensor data, GPS information (including speed and position), and the map.The main difference from the training phase is that sensor data are transmitted from Arduino to Raspberry Pi via I$^2$C, and gear shifting is executed according to the results predicted by Raspberry Pi.

\section{Gear Analysis System} 

The proposed gear prediction methods are based on machine learning techniques,  including XGBoost \cite{chen2016xgboost}, LightGBM \cite{ke2017lightgbm}, CatBoost \cite{dorogush2018catboost}, Random Forests \cite{breiman2001random}, Deep Forest \cite{zhou2019deep}, and neural networks.In general,  Random Forests maintain a certain level of effectiveness in the classification task, and Deep Forest is inspired by the neural network approaches based on Random Forests.On the datasets, neural networks do not exhibit good performance.Thus, Deep Forest is used for evaluation in this work, rather than general neural networks.Moreover, boosting with multiple algorithms is recognized as an effective approach for classification tasks.We employ XGBoost, LightGBM, and CatBoost for optimization.XGBoost adopts a pre-defined split point strategy instead of point-wise testing.It handles missing features effectively, and improves data access speed with data partitioning and compression.LightGBM utilizes GOSS, EFB, and a leaf-wise growth strategy to enhance the computational efficiency, while CatBoost is optimized by feature combination and mitigation of gradient bias.

Finally, neural networks are selected due to their popularity.The neural network-based prediction method developed in this work is based on Artificial Neural Networks (ANN) \cite{wang2003artificial}, with the incorporation of ResNet and U-Net architectures in model design \cite{he2016deep}.ResNet is utilized to improve prediction capability while avoiding excessively deep network structures.Thus, the residual connections are introduced to maintain performance under a relatively shallow architecture.Moreover, to consider more historical gear information and retain access to original features, the upsampling and downsampling mechanisms from U-Net are adopted.It allows the network to preserve references to previous gear information in deeper layers, and prevent the dilution of information as the number of nodes increases.

For input features, in addition to heart rate, pedal pressure, environment temperature, IMU, GPS, and moving speed, maps and previous gear states are also incorporated into the model.The use of previous gear information aims to reduce frequent gear switching.When the model makes decisions solely based on real-time information without considering the previous gear states, prediction results might fluctuate between two adjacent gears, leading to frequent gear changes in a short time interval.From the general user experience perspective, it is preferable to have a stable riding mode rather than pursuing more efficient energy-saving.By incorporating the previous gear information, an inertia effect introduced during the gear transitions, while retaining the effectiveness of real-time sensor data.

\begin{figure}[tb]
    \centering
    \subfloat[XGBoost]{
        \includegraphics[width=0.7\linewidth]{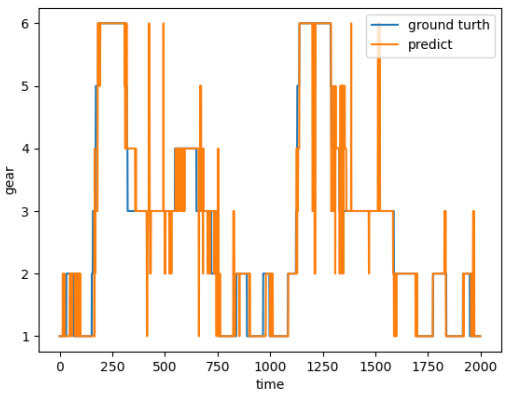}
        \label{without previous gear:a}
    }
    \par
    \subfloat[Deep Forest]{
        \includegraphics[width=0.7\linewidth]{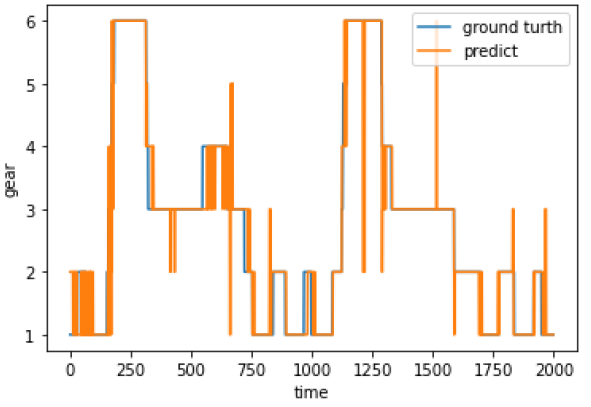}
        \label{without previous gear:b}
    }
    \caption{When performing gear prediction without considering the
    previous gear state, the overall accuracy is good but frequent
    gear switching is observed. The prediction results without
    incorporating past gear information for training obtained from
    (a) XGBoost, and (b) Deep Forest.}
    \label{without previous gear}
\end{figure}

When performing gear prediction without considering the previous gear state, the overall accuracy is good but frequent gear switching is observed, as shown in Fig.~\ref{without previous gear}.The prediction results of Deep Forest and XGBoost without incorporating the historical data for network training have frequent gear changes occurred.Although it is inconsistent with typical human riding patterns, directly incorporating previous gear information leads to excessive reliance, resulting in a significant prediction bias.To address this issue, this paper proposes a two-stage training and prediction framework.
In the first stage, the prediction is conducted without including previous gear states, leading to high-frequency gear switching.Taking this output as the previous gear, the dependence on the ground truth is alleviated.Hence, the prediction results from the first stage are incorporated into the features of the preceding step.The second stage then utilizes this augmented feature set for training to achieve the balance between frequent gear changes and accurate gear selection.

The information of road infrastructure from the map is also incorporated for gear analysis.Although the interferences from traffic signals and intersections might not necessarily result in significant changes in the rider's physiological states, adjusting the gear in advance can facilitate an earlier restart from a full stop.Since such traffic signs and regulations are generally not associated with the terrain variations, they need to be explicitly considered during gear analysis.Thus, OpenStreetMap is used to query the current latitude and longitude, determine if there are critical surrounding markers that may influence decision-making, and record them as reference information for training.


\section{Datasets}

Existing datasets for bicycle related applications are mainly utilized for bicycle design \cite{regenwetter2022biked}, cycling infrastructure \cite{ferster2023developing}, route choice \cite{lukawska2023joint}, riding traffic \cite{miah2023estimation}.They do not provide the critical factors for {\it in situ} decision-making, including road slope, rider physiological state, and environmental conditions.Hence, this work constructs new datasets for training and testing purposes.The collected data include rider's heart rate, GPS trajectories, bicycle inclination, pedal pressure, environmental temperature, cycling speed, gear position, and the map information.Since each sensor acquires data at a different time interval, the first gear recording time is used as a reference for synchronization and interpolation to align the sampling timestamp required by model training.To prevent the negative riding experience due to frequent gear transitions, data pre-processing is conducted.When the gear change exceeding one level is observed in the collected data, interpolation is applied to fill intermediate gear states, and the associated sensor data are incorporated into the dataset.This ensures the model to learn patterns that are more consistent with actual riding behavior.

\begin{figure}[tb]
    \centering
    \subfloat[]{
        \includegraphics[height=0.415\linewidth]{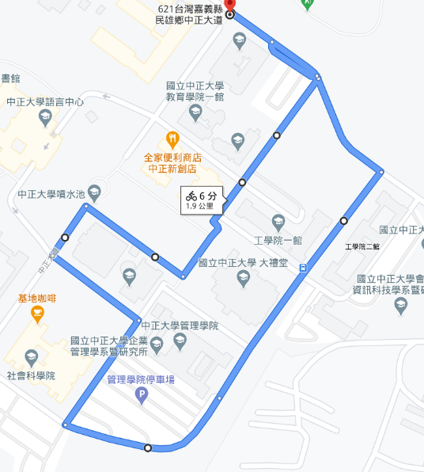}
        \label{school1:a}
    }
    \subfloat[]{
        \includegraphics[height=0.415\linewidth]{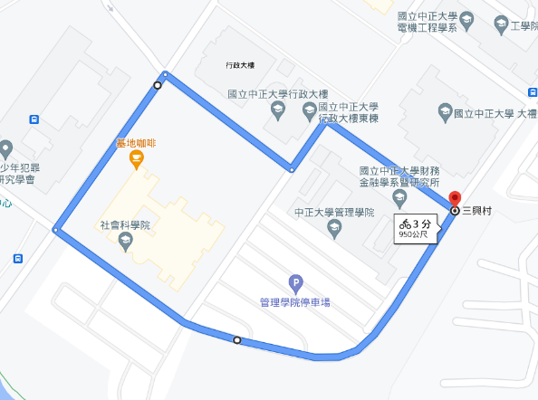}
        \label{school1:c}
    }
    \par
    \subfloat[]{
        \includegraphics[height=0.488\linewidth]{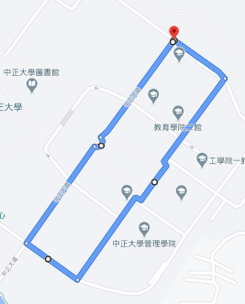}
        \label{school1:b}
    }
    \subfloat[]{
        \includegraphics[height=0.488\linewidth]{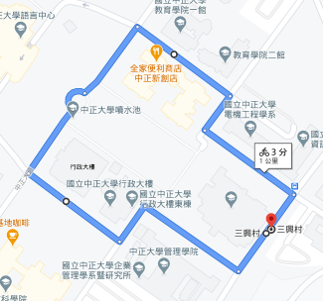}
        \label{school1:d}
    }
    \par
    \subfloat[]{
        \includegraphics[height=0.405\linewidth]{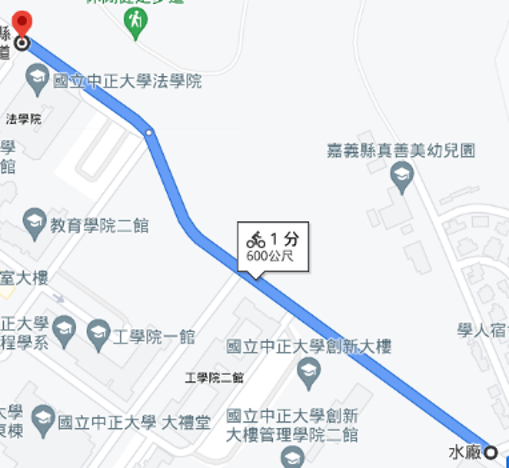}
        \label{school1:e}
    }
    \subfloat[]{
        \includegraphics[height=0.405\linewidth]{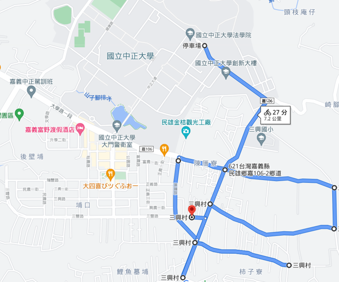}
        \label{school1:f}
    }
    \caption{The main routes used for data collection in the campus
    and suburban areas. A total of 50,000 samples were collected
    and used for training in our dataset.}
    \label{school1}
\end{figure}

Our datasets are created for both on-campus and off-campus environments.The campus scenario is closed, and the data are collected along predefined routes.In contrast, the off-campus region is relative open, where actual moving trajectories might slightly deviate from planned routes, and riding behavior will differ from that observed on campus.Fig.~\ref{school1:a} -- \ref{school1:e} illustrate the on-campus data collection routes. Each includes downhill, uphill, and flat road conditions, with two routes contain many road markers.There are approximately 10,000 samples in each route, resulting in a total number of 50,000 for training.The off-campus data collection route is shown in Fig.~\ref{school1:f}, which also contains roughly 50,000 samples for training.

\begin{figure}[tb]
    \centering
    \subfloat[On-campus testing route.]{
        \includegraphics[height=0.9\linewidth,angle=270]{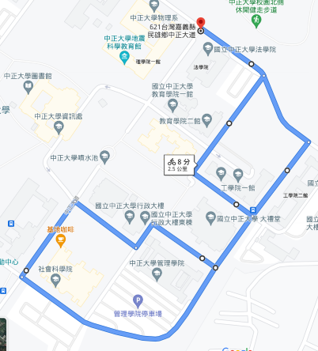}
        \label{oncampus-test}
    }
    \par
    \subfloat[Off-campus testing route.]{
        \includegraphics[width=0.9\linewidth]{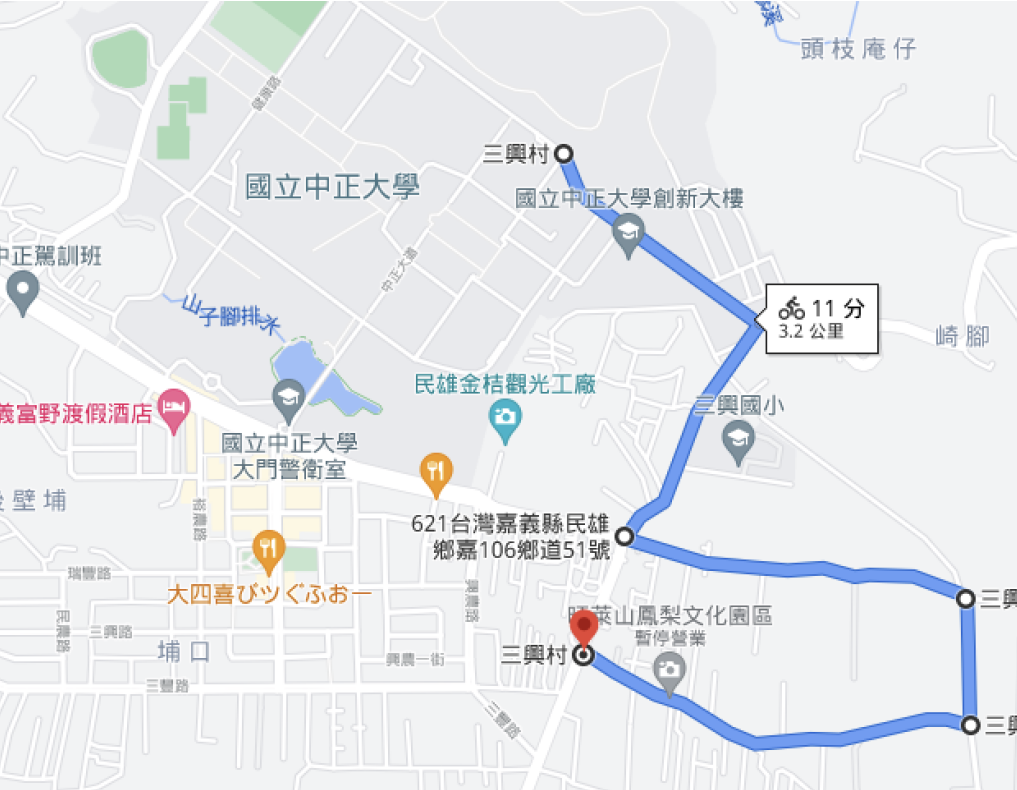}
        \label{offcampus-test}
    }
    \caption{The testing routes of on-campus and off-campus
    environments. It shows different riding behaviors in
    these application scenarios.}
    \label{testingroute}
\end{figure}

To evaluate the impact of different sensor information on prediction performance, various configurations with individual sensor input only, and all sensor data but GPS are tested.The on-campus and off-campus testing routes are depicted in Fig.~\ref{oncampus-test} and \ref{offcampus-test}, respectively.All evaluations are conducted and compared using XGBoost since it shows superior performance in the experiments.

The results indicate that when only pedal pressure data are used for decision-making, although the predictions are slightly close to the ground truth during pedaling, the high-frequency oscillations between two adjacent gears frequently occur.This instability is due to unclear variations in pressure signals and the inconsistency of pedaling force.When only speed is used, the prediction is closer to the ground truth.However, a certain degree of delay is observed, which is likely caused by the time required for speed to stabilize when environmental conditions change.As a result, the speed information alone is insufficient for real-time decision-making.

When only IMU data are used, the performance is unsatisfactory and fails to produce effective predictions.This is likely due to the IMU being mounted on the bicycle handlebar, which frequently undergoes rotation, and introduces significant noise.To verify the effectiveness of  IMU when combined with other sensors, experiments incorporating speed and pressure data are conducted.The results demonstrate the combination of speed, IMU, and pressure achieves better performance and accuracy compared to using speed and pressure only.This indicates that although IMU alone is ineffective, it can provide complementary information when integrated with other sensors.

For GPS evaluation, in the on-campus environment, which is relatively structured and exhibits clear slope variations, riders tend to adopt consistent gear usage at specific locations.Thus, using only the GPS information can achieve a certain level of accuracy.However, when GPS data are excluded, although the prediction exhibits similarity to the ground truth, the accuracy is not satisfactory, indicating that GPS is essential in structured environments.In contrast, some segments in off-campus routes consist of long uphill and downhill  with minimal variations in terrain, and the gear selection relies more on rider perception.Consequently, GPS only yields inferior performance, whereas excluding GPS and relying on other sensor data result in better prediction results.

The observation has indicated that GPS can provide highly reliable decisions in a structured environment with clear scene variations.However, in the environments with less distinguishable changes, additional information is required to support the decision-making in a manner that aligns with rider's behaviors.In certain road segments where the outbound path is uphill and the return path is downhill, the absence of direction might lead to misleading prediction.Thus, the latitude and longitude from the previous time step are incorporated to acquire the location information during riding.In summary, there is no single type of data can produce an effective gear prediction result.Except for GPS in certain scenarios, integrating multiple input sources significantly improves prediction accuracy compared to relying on a single sensor.

\begin{figure}[tb]
    \centering
    \includegraphics[width=0.7\linewidth]{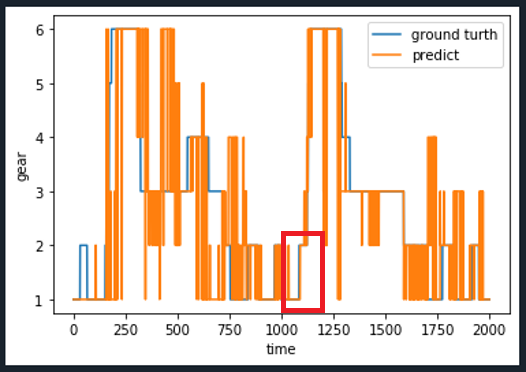}
    \caption{The gear prediction results obtained from the on-campus
    route shown in Fig.~\ref{oncampus-test}. The marked regions
    indicate that gear shifts are performed in advance as the rider
    passes the corresponding locations on the map.}
    \label{fig:schoolresult}
\end{figure}


\section{Experimental Results}

In the experiments, data are collected along the route shown in Figure \ref{testingroute} to construct the dataset for evaluating the performance of various algorithms.The dataset covers scenarios presented in the training dataset, although the actual riding paths are not identical.To evaluate the effectiveness of gear shift prediction, the metric is defined by

\begin{equation}
  score = acc - \frac{osc}{N}
\end{equation}
where $acc$ is the prediction accuracy given by $N$ consecutive samples, $osc$ represents the gear switching frequency defined as
\begin{equation}
osc =\sum_{i=0}^{N - w} \left\{ \begin{array}{ll} 0 & \mu(i) < 2 \\ \mu(i) & \mu(i) \ge  2 \end{array} \right.
\end{equation}
where $w$ is a sliding window less than $N$ to scan the sampling period of testing data, and 
\begin{equation}
  \mu(i) =\sum_{i=j}^{j+w-1} s(j), \quad s(i)  = \left\{ \begin{array}{ll}
 0, & G(i) = G(i+1) \\
 1, & G(i) \neq G(i+1) 
\end{array} \right.
\end{equation}

with $G(i)$ denoting the gear position at the time instant $i$.This evaluation mechanism aims to prevent frequent
gear switching.If the number of gear changes exceeds two within a predefined time interval, it is accumulated and divided by the total number of samples for scoring.

\begin{figure*}[t]
    \centering

    \subfloat[Gear shift prediction using a neural network.]{
        \begin{minipage}{0.3\linewidth}
            \centering
            \includegraphics[width=\linewidth]{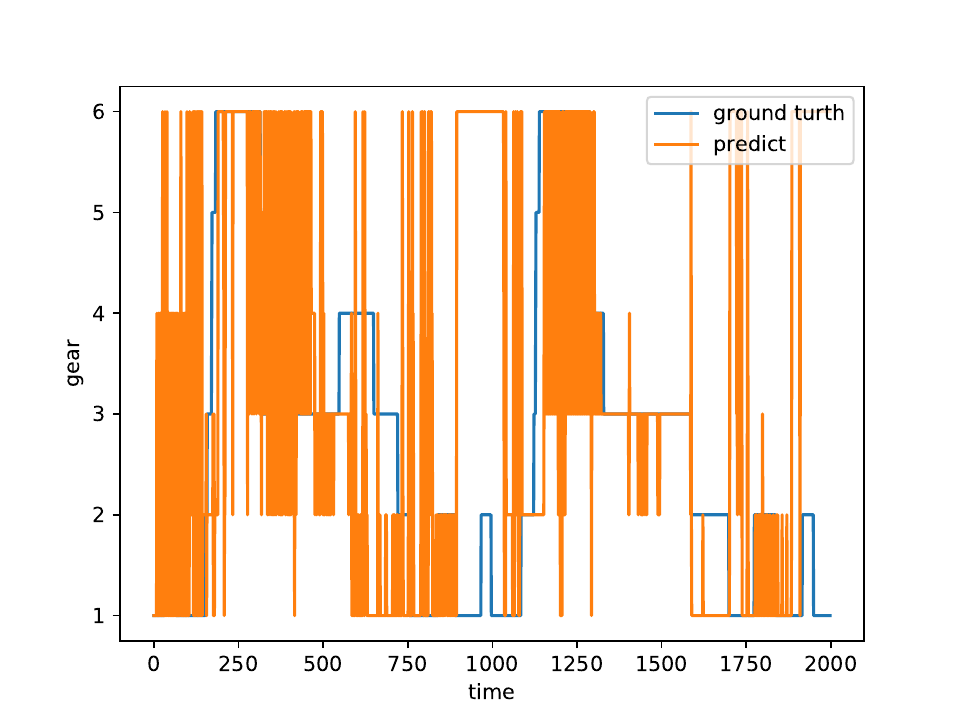}\\
            \includegraphics[width=\linewidth]{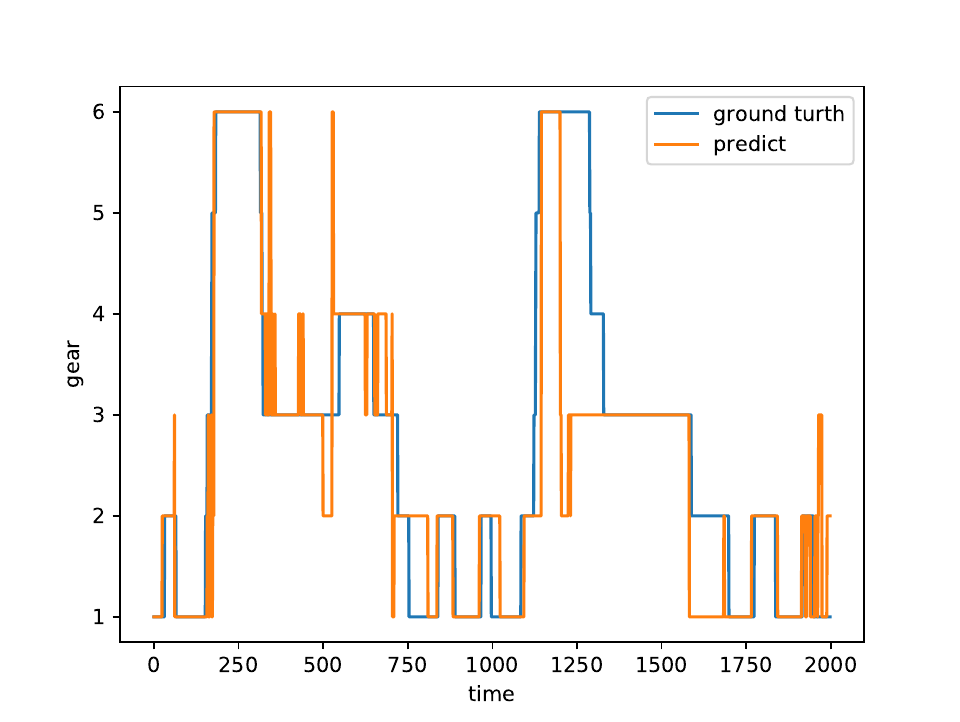}
        \end{minipage}
        \label{fig:WithWithoutGearNN}
    }
    \subfloat[Gear shift prediction using Random Forest.]{
        \begin{minipage}{0.3\linewidth}
            \centering
            \includegraphics[width=\linewidth]{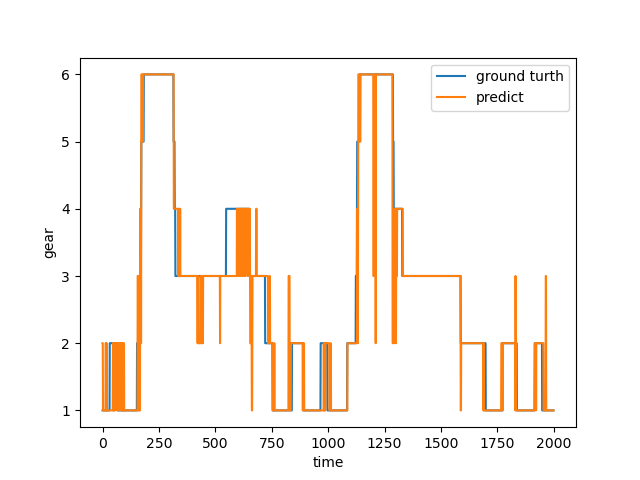}\\
            \includegraphics[width=\linewidth]{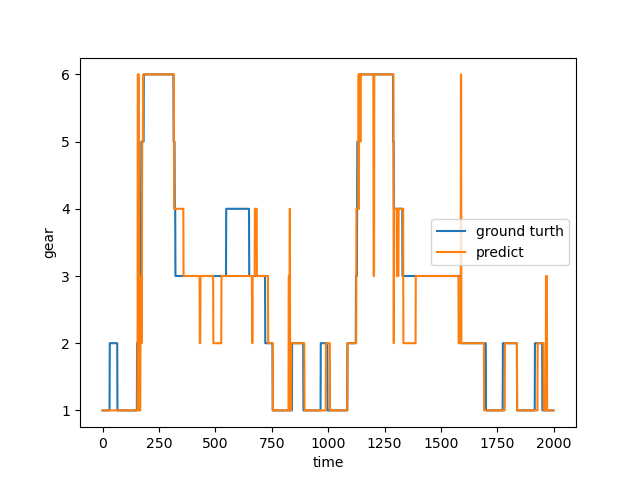}
        \end{minipage}
        \label{fig:WithWithoutGearRF}
    }
    \subfloat[Gear shift prediction using Deep Forest.]{
        \begin{minipage}{0.3\linewidth}
            \centering
            \vspace{10pt}
            \includegraphics[width=\linewidth]{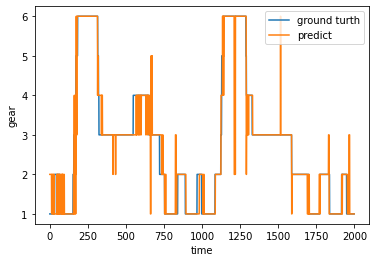}\\
            \vspace{8pt}
            \includegraphics[width=\linewidth]{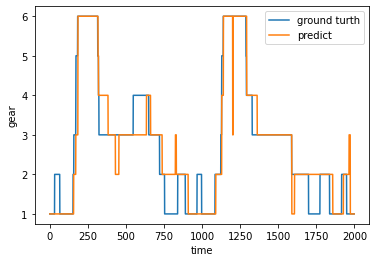}
        \end{minipage}
        \label{fig:WithWithoutGearDF}
    }

    \caption{The gear shift prediction results using neural network,
    Random Forest, and Deep Forest with and without the previous
    gear information.}
    \label{fig:WithWithoutGear}
\end{figure*}

First, a neural network is employed for gear shift prediction analysis.The testing data include several important map-based markers.Fig.~\ref{fig:schoolresult} shows the gear prediction result derived from the on-campus route as depicted Fig.~\ref{oncampus-test}.The region marked with the red box indicates the gear is shifted in advance when riding passing the marker locations on the map.To investigate the effect of previous gear information on the proposed model, two configuration are compared under the same architecture: with and without incorporating the previous gear status.Fig.~\ref{fig:WithWithoutGearNN}  shows the prediction results with and without previous gear states, respectively.It is seen that without considering the past information, frequent oscillations occur; whereas incorporating previous gear results in behaviors more consistent with human riding.

Random Forests and Deep Forest are then employed for gear shift prediction.Top of Fig.~\ref{fig:WithWithoutGearRF} shows the result using the original Random Forests.Despite the overall accuracy, the gear shifting frequency remains high.By incorporating the previous gear status, as illustrated in the bottom of Fig.~\ref{fig:WithWithoutGearRF}, the accuracy maintains while the oscillations are reduced.The experiments are conducted using both on-campus and off-campus datasets. 
When both datasets are combined for training, the overall improvement is limited due to differences in riding environments.
Similar observations are also obtained from the evaluation of Deep Forest.Fig.~\ref{fig:WithWithoutGearDF} shows predicted gear shifting timing with and without prior gear information. 

\begin{figure*}[t]
    \centering
    \subfloat[XGBoost]{
        \includegraphics[height=0.23\linewidth]{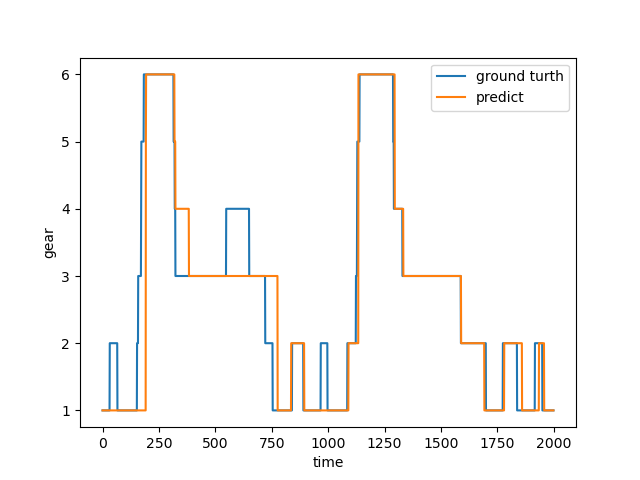}
        \label{:a}
    }
    \subfloat[LightGBM]{
        \includegraphics[height=0.23\linewidth]{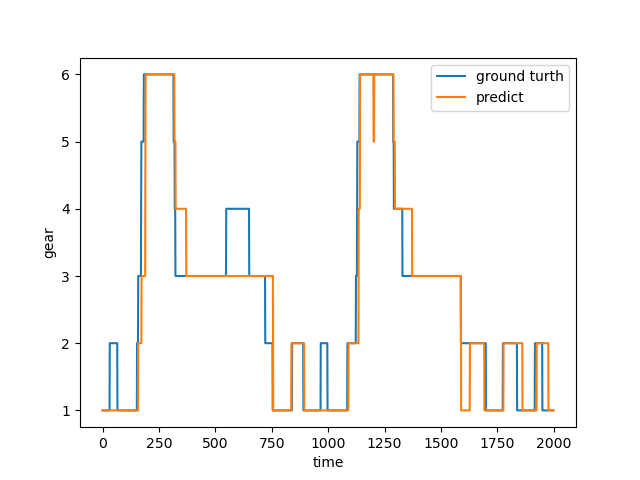}
        \label{:b}
    }
    \subfloat[CATBoost]{
        \includegraphics[height=0.23\linewidth]{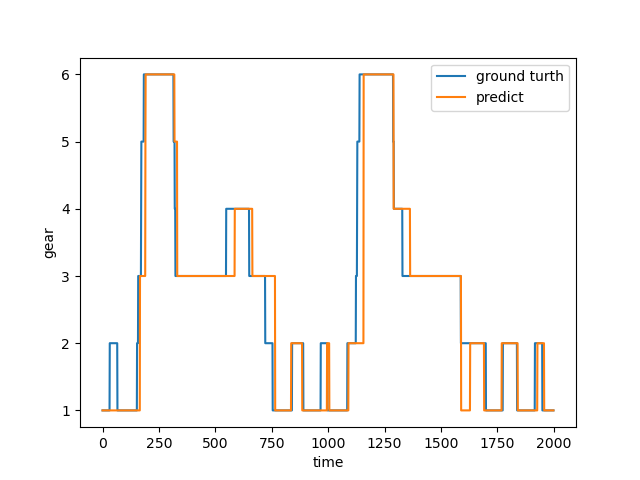}
        \label{:c}
    }
    \caption{The evaluation results using XGBoost, LightGBM
    and CATBoost with the past gear information.}
    \label{final}
\end{figure*}

Finally, XGBoost, LightGBM, and CatBoost are utilized to analyze riding data, with prediction results presented in Fig.~\ref{:a} -- \ref{:c}, respectively.For these algorithms, when the past gear status is not incorporated, although the prediction is close to the ground truth, the accuracy is not high and frequent gear switching occurs.By adopting  the proposed two-stage training approach, CatBoost achieves gear shifting timing that is highly consistent with the ground truth. XGBoost and LightGBM also provide better prediction results compared to neural networks, Deep Forest, and Random Forests.

\begin{table*}[tb]
\caption{The prediction accuracy of XGBoost, CatBoost, LightGBM, Deep Forest, Random Forests, and neural networks.}
\label{ALLscore}
\centering
\begin{tabular}{lcccccc}
\toprule
 & XGBoost & CATBoost & LightGBM & Random Forests & Deep Forest & Neural Network \\
\midrule
Campus        & 0.785 & \textbf{0.808} & 0.732 & 0.727 & 0.685 & 0.610 \\
Campus (All)  & 0.687 & \textbf{0.800} & 0.756 & 0.746 & 0.650 & 0.586 \\
Suburb        & \textbf{0.669} & 0.515 & 0.361 & 0.642 & 0.456 & 0.478 \\
Suburb (All)  & 0.440 & 0.558 & 0.389 & \textbf{0.688} & 0.396 & 0.481 \\
\bottomrule
\end{tabular}
\end{table*}

Table~\ref{ALLscore} tabulates the prediction accuracy of XGBoost, CatBoost, LightGBM, Deep Forest, Random Forests, and neural networks on both on-campus and off-campus datasets, where `All' indicates training with both datasets.The results indicate that XGBoost and CatBoost achieve higher scores, suggesting that gradient boosted tree methods are particularly suitable for the datasets used in this study.Although LightGBM is also a boosting-based tree algorithm, its relatively lightweight design and the smaller dataset compared to the originally used \cite{ke2017lightgbm} may lead to inferior performance.In addition, Random Forests achieve slightly lower accuracy than XGBoost and CatBoost, while Deep Forest performs even worse than Random Forests.This indicates that riding data do not require highly complex model structures to achieve good performance.In addition, the experimental results have demonstrated that neural network-based methods are not suitable for the gear shift prediction in this work, while the tree-based algorithms can achieve superior performance.

\begin{table}[tb]
\caption{Performance evaluation with reduced data sizes of 30\% and 60\% for model training.}
\label{limited_data_1}
\centering
\begin{tabular}{ccccc}
\toprule
30\% & XGBoost & Random Forests & LightGBM & CATBoost \\
\midrule
Campus & \textbf{0.718} & 0.663 & 0.240 & 0.619 \\
Suburb & 0.305 & \textbf{0.453} & 0.260 & 0.250 \\
\bottomrule
\end{tabular}

\medskip

\begin{tabular}{ccccc}
\toprule
60\% & XGBoost & Random Forests & LightGBM & CATBoost \\
\midrule
Campus & 0.608 & 0.703 & 0.561 & \textbf{0.743} \\
Suburb & 0.390 & 0.386 & 0.076 & \textbf{0.569} \\
\bottomrule
\end{tabular}
\end{table}

To further evaluate whether the collected data are sufficient for model training, experiments are conducted on LightGBM, Random Forests, XGBoost, and CatBoost using reduced data sizes of 30\%  and 60\%.The results are shown in Table~\ref{limited_data_1}.All methods adopt the two-stage training approach with previous gear information, and are trained separately on on-campus and off-campus datasets.From the table, it is observed that for the on-campus dataset, the results obtained using 30\% of the data are generally lower than the ones using 60\%, while the results with 60\% are close to those obtained with the full dataset.It indicates that the on-campus dataset is sufficient for handling gear shifting in the environments.For the off-campus dataset, although the results with 60\% of data are generally better than those with 30\%, a noticeable gap remains compared to using the full dataset, suggesting that additional data are required to effectively handle the off-campus scenario.

\begin{figure} 
  \centering
  \subfloat[XGBoost]{
    \includegraphics[width=0.5\linewidth]{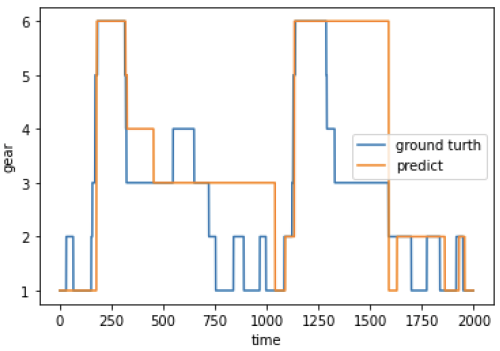}
    \label{ten_gear:a}
  }
  \subfloat[CatBoost]{
    \includegraphics[width=0.445\linewidth]{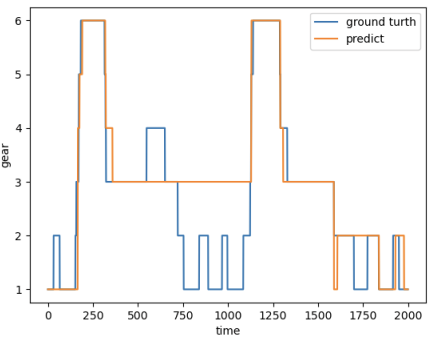}
    \label{ten_gear:b}
  }
  \caption{The evaluation on incorporating previous gear information from the past ten time steps for (a) XGBoost, and (b) CatBoost.}
  \label{ten_gear}
\end{figure}

To evaluate whether using one gear state from the previous time step is sufficient, experiments are conducted by incorporating the gear information from past ten time steps.As shown in Fig.~\ref{ten_gear}, the results are worse than using only one previous gear.It is mainly due to the fact that gear states do not change frequently, which biases the network towards maintaining the same gear and leads to suboptimal performance.

\section{Conclusion}

This paper proposes a bicycle gear shift prediction approach that  integrates both environmental information and physiological data.An intelligent bicycle platform was employed to collect real-world riding data.Several machine learning techniques are implemented to analyze and predict gear shifting behavior, including Deep Forest, Random Forests, LightGBM, CATBoost, XGBoost, and neural networks.Experimental results indicate that our two-stage training framework is very effective for gear shift prediction, especially when XGBoost and CATBoost algorithms are adopted.Furthermore, incorporating the previous gear state as an input feature produces predictions that better reflect natural human riding behavior.

\addtolength{\textheight}{-16.9cm}


References are important to the reader; therefore, each citation must be complete and correct. If at all possible, references should be commonly available publications.

\bibliographystyle{IEEEtran}
\bibliography{references}


\end{document}